\documentclass[pdflatex,sn-mathphys-num]{sn-jnl}

\usepackage{graphicx}
\usepackage{multirow}
\usepackage{amsmath,amssymb,amsfonts}
\usepackage{amsthm}
\usepackage{mathrsfs}
\usepackage[title]{appendix}
\usepackage{xcolor}
\usepackage{textcomp}
\usepackage{manyfoot}
\usepackage{booktabs}
\usepackage{url}
\usepackage{algorithm}
\usepackage{algorithmicx}
\usepackage{algpseudocode}
\usepackage{listings}
\usepackage{comment}
\usepackage{tabularx}

\theoremstyle{thmstyleone}

\theoremstyle{thmstyletwo}

\theoremstyle{thmstylethree}

\begin{document}

\title[RedoX Battery Hub]{A file-level catalog of cells and test conditions for leakage-aware machine learning on public battery data}

\author*[1]{\fnm{Emanuele} \sur{Nicoletti}}\email{emanuele.nicoletti@polimi.it}

\author[1]{\fnm{Fabrizio} \sur{Pittorino}}\email{fabrizio.pittorino@polimi.it}

\author[2]{\fnm{Wesley Qi Tong} \sur{Poh}}\email{wesley.poh@infineon.com}

\author[2]{\fnm{Simon} \sur{Achatz}}\email{simon.achatz@infineon.com}

\author[1]{\fnm{Manuel} \sur{Roveri}}\email{manuel.roveri@polimi.it}

\affil*[1]{\orgdiv{Department of Electronics, Information and Bioengineering}, \orgname{Politecnico di Milano}, \orgaddress{\street{Piazza Leonardo da Vinci 32}, \city{Milan}, \postcode{20133}, \country{Italy}}}

\affil[2]{\orgname{Infineon Technologies AG}, \orgaddress{\street{Am Campeon 1-15}, \city{Neubiberg}, \postcode{85579}, \country{Germany}}}

\abstract{
Battery machine learning models learn from public data in which experiments often test several cells under one condition.
Such cells form a condition group, and we call them twins.
When twins fall on both sides of a split, the test includes conditions already seen in training.
Whether this is leakage depends on the claim.
Matching a split to the claim, and measuring how many test cells have a twin in training, needs file-level metadata that most public datasets lack.
RedoX Battery Hub is a catalog of public battery datasets that provides it.
Of 441 experiments, 434 have a specification of their test conditions.
A metadata record describes the system, the cells, the tests and the supported tasks.
A parser converts the raw files into one schema.
An AI agent wrote these records, scripts checked them against the sources, and an author reviewed the unconfirmed cases.
Split tools build splits matched to a claim and report the exposure of any split.
}


\maketitle

\section{Background \& Summary}\label{sec:background}

Batteries store energy in vehicles, in electric grids and in portable devices~\cite{goodenough2013,fichtner2022,mviri2022,li2024}.
Machine learning is now a common tool to estimate their state and to predict their lifetime~\cite{severson2019,wang2025,patel2025,ntombela2026}.
These models learn from measured data.
Many research groups have published such data, and reviews and curated lists help users find them~\cite{dosreis2021,hasib2021,ward2022,liu2024,gasper2023,lappemic2023}.

The design of battery experiments creates a specific risk for these models.
Many studies test several cells of one type under the same protocol, at the same temperature and at the same rates.
Such cells form a condition group, and we call them twins.
A split by cell can put one twin in the training set and another in the test set.
The test then includes conditions that the model has already seen in training.
Whether this is leakage depends on the claim.
A split by cell is the right test for new cells under known conditions.
It is not the right test for a claim about new conditions.
Leakage of this kind gives overly optimistic results in machine learning~\cite{kapoor2023}, and features that encode the cycling protocol inflate the accuracy of battery lifetime models~\cite{geslin2023}.
A companion study, in preparation, measures the effect of twin leakage on battery benchmarks.
It finds twins in the test sets of several benchmarks and datasets.
Benchmark labels can miss them, and a map from files to cells exposed defects of published splits that their labels do not show.
The size of the effect varies even within one campaign, and a score cannot reveal it.
The share of test cells with a twin in training, called exposure, must therefore be computed for every split.
In the catalog presented here, most experiments whose cells are grouped by condition hold twins (Table~\ref{tab:twins}).
Computing exposure needs metadata at the level of the file.
Such metadata state which cell each file belongs to and which cells form a condition group.

Public datasets give this information in articles and README files, in a form that code cannot read.
The mapping from files to cells is often implicit in file names or folder layouts, and it differs from one dataset to the next.
The Battery Data Commons registry indexes public battery datasets with structured metadata~\cite{bdc}.
Its records describe whole datasets and hold no entry per cell or per test condition.
Its authors name richer descriptions of the test design as a future direction, and they state that the registry does not convert the source files into a common format.
Several platforms and libraries convert or host selected datasets in common structures~\cite{batteryarchive,herring2020,zhang2024,tan2025,zhu2026}.
Each of them covers only a limited number of datasets that its authors chose to support.
Most of them centre on ageing and lifetime prediction.
Data for other tasks, such as state estimation under dynamic loads or the study of thermal runaway, fall largely outside their scope.

This Data Descriptor presents RedoX Battery Hub, a catalog of public battery datasets that records this file-level metadata.
For most experiments, a test-condition specification assigns each raw file to a cell and each cell to a condition group (Tables~\ref{tab:content} and~\ref{tab:twins}).
The cells of a condition group are twins.
With these groups, a split can keep every condition group on one side, and the exposure of any existing split can be measured.
The catalog adds further parts to each experiment.
A metadata record describes the battery system, the cells, the test temperatures, the measured variables, the types of test and the prediction tasks that the data support.
A parser converts the raw files into one schema through a shared conversion engine.
Validation files record the source of each metadata value and the outcome of each check.
Split tools build splits at the level of the cell, the condition, the experiment or the dataset, and they report what each split measures.
Where the Battery Data Commons registry indexes a dataset, the catalog stores the identifier of the registry, so that both resources can be used together.
Table~\ref{tab:content} gives the size of the catalog.

People can use it through an application, and AI agents can use it through a Model Context Protocol server.
Its intended users train and evaluate machine learning models on one dataset or on many datasets at once.
The parsers and the written workflow also let users add new datasets in the same format.

\section{Methods}\label{sec:methods}

\begin{figure*}[t]
\centering
\includegraphics[width=\textwidth]{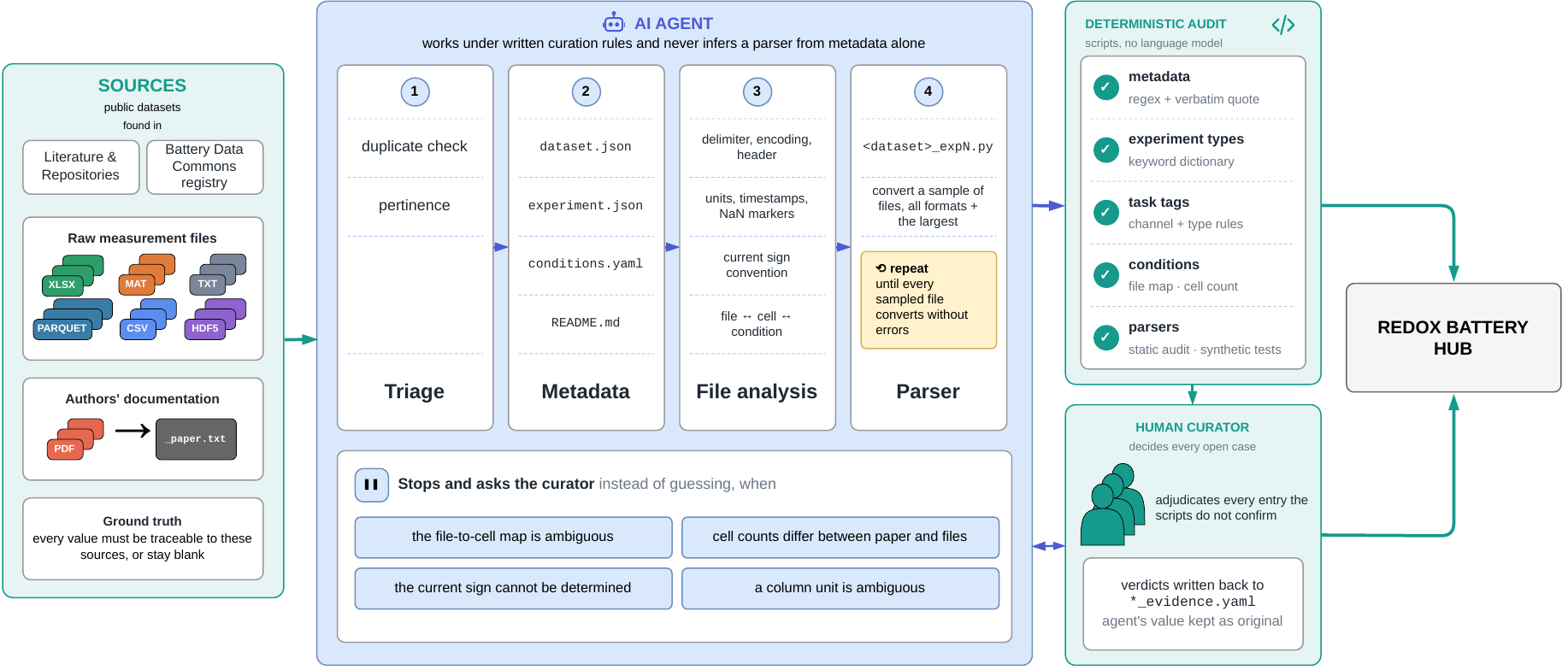}
\caption{Construction of the catalog.
Sources: datasets found in the literature, in general repositories and in the Battery Data Commons registry, with their raw files and the documents of their authors.
AI agent: triage, metadata, analysis of the raw files and parser, written under fixed rules.
The agent stops and asks the curator in the cases listed at the bottom.
Deterministic audit: scripts without a language model check the metadata, the experiment types, the task tags, the test conditions and the parsers.
Human curator: decides every entry that the scripts do not confirm and writes the verdict into the evidence files.
Right: the content of the catalog and the ways to access it.}
\label{fig:pipeline}
\end{figure*}

The catalog was built one dataset at a time with a fixed workflow (Fig.~\ref{fig:pipeline}).
An author collected the raw files and the documentation of each dataset.
An AI agent wrote the metadata, the parser and the test-condition specification of each experiment under written rules.
Deterministic scripts checked the output of the agent.
An author decided every case that the scripts did not confirm (Technical Validation).
The agent was Claude Code (Anthropic) running Opus 5.5 and Fable 5.2, used between September and December 2026.
Its written rules are released with the catalog (Code Availability).
Beyond this agent, a large language model (Claude, Anthropic) was used to polish the language of this paper.
The authors checked all text and take responsibility for it.
Technical Validation states which of its outputs were checked by scripts and which were reviewed by an author.

\subsection{Collection of the datasets}\label{subsec:collection}

The datasets come from the literature and from general repositories such as Zenodo, Mendeley Data, figshare and institutional archives.
Further datasets come from the public list of the Battery Data Commons registry.
From this list, records with downloadable time series were taken first.

Each candidate dataset passed a triage before any other work.
The agent checked that the dataset was not already in the catalog, by its DOI, by its title and by a table of the records shared with the registry.
It checked that the files hold time series measured on cells, modules, packs or systems in the field.
Datasets that hold only images, tomography, extracted features or the values behind the figures of a paper were left out.
The agent recorded the licence of every dataset and flagged licences that are unknown or restrict commercial use or derivatives.

For every accepted dataset, an author downloaded the raw files and the documentation of the data authors.
The documentation includes the article, its supplementary material, the description on the repository page and the README files shipped with the data.
Articles were converted to plain text with \texttt{pdftotext} and kept as one file per dataset (\texttt{\_paper.txt}).
These texts are the sources against which the catalog was checked.
The raw files were never modified.
The relative path of each raw file is listed in a file list of its experiment (\texttt{files.txt}).

\subsection{Datasets and experiments}\label{subsec:experiments}

A dataset is one published record, usually with one DOI.
An experiment is a part of a dataset with one cell type, one test campaign and one file layout.
A new experiment starts wherever the cell model, the file format or the column layout changes.
One parser therefore serves all files of an experiment.
When one raw file holds several cells, a preliminary script splits it into one file per cell before conversion.
The README of the experiment names this script.

The agent worked under written rules.
Before writing a parser, it opened the raw files of each kind and recorded the separator, the header, the encoding, the column names and units, the time format, the current sign convention, the placeholders for missing values and the mapping from files to cells.
The rules forbid a parser written from the metadata alone.
The rules ask the agent to leave a field empty when no source states its value. Values that the review found in no source were kept and flagged (Technical Validation).
The agent had to stop and ask the curator instead of guessing in the following cases:
\begin{itemize}
  \item the mapping from files to cells is unclear,
  \item the article and the files disagree on the number of cells,
  \item the sign of the current cannot be determined,
  \item the unit of a column is ambiguous.
\end{itemize}
Each parser was then run on a sample of files of its experiment.
The sample covers every kind of file, includes the largest file and, where possible, a file from another cell or temperature.
Technical Validation states how the parsers were checked.

\subsection{Metadata}\label{subsec:metadata}

Each experiment record describes the battery system, the cell, the test temperatures in degrees Celsius, the measured variables, the experiment types and the supported tasks.
Experiment types come from a fixed vocabulary (Table~\ref{tab:vocab}).
An experiment carries every type that occurs in its files.
Supported tasks come from a fixed vocabulary of prediction tasks (Table~\ref{tab:vocab}).
A task tag needs the variables that the task uses.
It also needs a type of test from which the task can be built.
Table~\ref{tab:vocab} gives both conditions for every task.
A task tag states that the experiment holds the variables and a type of test that the task needs.
It does not state that a benchmark exists for the task on that experiment.

\begin{table}[ht]
\centering
\caption{Vocabularies of the experiment records, with the number of experiments that carry each term. A task tag needs the variables of the second column and at least one experiment type of the third column.}\label{tab:vocab}
\footnotesize
\begin{tabular}{>{\raggedright\arraybackslash}p{0.19\textwidth}>{\raggedright\arraybackslash}p{0.29\textwidth}>{\raggedright\arraybackslash}p{0.32\textwidth}r}
\toprule
Experiment type & \multicolumn{2}{l}{What the files contain} & Exp. \\
\midrule
Cycling & \multicolumn{2}{>{\raggedright\arraybackslash}p{0.63\textwidth}}{Full charge and discharge cycles, capacity check-ups and cycle ageing~\cite{edge2021}} & 288 \\
Pulse & \multicolumn{2}{>{\raggedright\arraybackslash}p{0.63\textwidth}}{Current pulses, for example HPPC, GITT or DCIR tests~\cite{bottiger2017}} & 140 \\
Drive Cycle & \multicolumn{2}{>{\raggedright\arraybackslash}p{0.63\textwidth}}{Dynamic load profiles, for example UDDS, WLTP or other driving profiles} & 100 \\
EIS & \multicolumn{2}{>{\raggedright\arraybackslash}p{0.63\textwidth}}{Electrochemical impedance spectroscopy~\cite{lazanas2023}} & 88 \\
OCV & \multicolumn{2}{>{\raggedright\arraybackslash}p{0.63\textwidth}}{Open-circuit voltage curves, measured slowly or after relaxation} & 87 \\
Field Data & \multicolumn{2}{>{\raggedright\arraybackslash}p{0.63\textwidth}}{Logs of vehicles, stationary storage or other systems in operation} & 35 \\
Fast Charge & \multicolumn{2}{>{\raggedright\arraybackslash}p{0.63\textwidth}}{Charging at high rates~\cite{tomaszewska2019}} & 34 \\
Abuse Test & \multicolumn{2}{>{\raggedright\arraybackslash}p{0.63\textwidth}}{Nail penetration, crush, overcharge, external heating or short circuit~\cite{borger2019}} & 28 \\
Calendar Ageing & \multicolumn{2}{>{\raggedright\arraybackslash}p{0.63\textwidth}}{Storage at a fixed state of charge and temperature~\cite{lam2025}} & 25 \\
ARC & \multicolumn{2}{>{\raggedright\arraybackslash}p{0.63\textwidth}}{Accelerating rate calorimetry~\cite{ding2025}} & 14 \\
MCC & \multicolumn{2}{>{\raggedright\arraybackslash}p{0.63\textwidth}}{Charging with several constant-current stages~\cite{yu2026}} & 8 \\
\midrule
Task & Variables needed & Experiment types that qualify & Exp. \\
\midrule
State of Charge (SoC) & Voltage and current, or a state of charge given in the data & Cycling, Drive Cycle, Pulse, Fast Charge, MCC, Field Data, OCV, EIS & 264 \\
State of Health (SoH)~\cite{wang2025} & Capacity, current, a given state of health or EIS & Cycling, Calendar Ageing, Fast Charge, MCC, Field Data, EIS, Drive Cycle & 224 \\
State of Energy (SoE) & Voltage, and current, energy or power & Cycling, Drive Cycle, Pulse, Fast Charge, MCC, Field Data & 170 \\
Temperature Estimation (TE) & A temperature & Cycling, Drive Cycle, Pulse, Fast Charge, MCC, Field Data & 148 \\
State of Power (SoP) & Voltage and current & Pulse, Drive Cycle & 109 \\
Remaining Useful Life (RUL)~\cite{patel2025} & Capacity, current, a given state of health or EIS & Cycling, Calendar Ageing, Fast Charge, MCC, Drive Cycle & 103 \\
End of Life (EoL)~\cite{severson2019} & Capacity, current, a given state of health or EIS & Cycling, Calendar Ageing, Fast Charge, MCC, Drive Cycle & 88 \\
Knee-Point Detection (KPD)~\cite{li2024kpd} & Capacity, current or a given state of health & Cycling, Calendar Ageing, Fast Charge, MCC, Drive Cycle & 47 \\
Thermal Runaway (TR)~\cite{borger2019} & A temperature & Abuse Test, ARC & 36 \\
Anomaly Detection (AD)~\cite{li2025} & Voltage, current or temperature & Field Data, Cycling, Drive Cycle & 26 \\
\bottomrule
\end{tabular}
\end{table}

\subsection{Parsers and conversion engine}\label{subsec:engine}

All parsers share one interface.
A column mapping links each raw column, by name or by position, to a standard variable name.
Each standard name has a fixed physical unit, and the parser converts the raw values into that unit.
A reading function opens each raw file and passes its content to the conversion engine.
Parsers keep the values as they were logged.
They correct or remove only clear errors of format or logging, and the README of the experiment lists them.

Charging current is positive in the catalog.
Each parser calls a shared function that computes the sum over the samples of the current times the gradient of the voltage.
When this sum is negative, the function flips the sign of every current channel of the file.
The engine repeats the check on every converted file.
For protocols outside this rule, for example when the voltage of a cell falls during charge, the parser sets the sign itself and declares it, and the engine leaves the sign unchanged.

Every converted file has a test time in seconds.
When the raw files have no time stamps, the parser builds a synthetic time from the order of the samples.
It then declares whether the synthetic time covers the whole experiment or only some files.

The engine runs a parser over the files of an experiment and writes one compressed Apache Parquet file per raw file.
It can resample the data onto a uniform time grid at a frequency chosen by the user.
Numerical channels are averaged within each time bin, ignoring values that are not finite.
Empty bins between measured values are filled by linear interpolation, except across gaps longer than a fixed limit (Table~\ref{tab:settings}).
A channel stays empty before its first and after its last measured value.
Discrete channels such as the cycle and step indices are carried forward and never averaged.
EIS files are not resampled.
Without resampling, the engine keeps the native sampling and the order of the rows and applies only the sign check.
The engine can also write the column labels of the Battery Data Format~\cite{BatteryDataFormat}.
Channels with no quantity in that format keep the name of the catalog.

\begin{table}[ht]
\centering
\caption{Default settings of the conversion engine and of the split tools.}\label{tab:settings}
\begin{tabularx}{\textwidth}{lXr}
\toprule
Component & Setting & Default \\
\midrule
Engine & Resampling frequency & 10 Hz \\
Engine & Longest gap filled by interpolation & 600 s \\
Planner within one experiment & Units searched exhaustively & up to 10 \\
Planner within one experiment & Extra ratio error accepted to keep rare cases in training & 0.04 \\
Split tools & Ratios of training, validation and test & 0.70, 0.15, 0.15 \\
Split tools & Level of the split & condition \\
Split tools & Share of test cells from one dataset that triggers a warning & above 0.5 \\
Split tools & Folds of cross-validation, and share held out for test & 5, 0.15 \\
\bottomrule
\end{tabularx}
\end{table}

\subsection{Test-condition specifications}\label{subsec:conditions}

The test-condition specification of an experiment (\texttt{conditions.yaml}) records which cell each raw file belongs to and under which condition each cell was tested.
A condition is the test protocol of a cell with its ambient conditions: the ambient temperature, the charge and discharge rates, the window of state of charge and the voltage limits.
The agent wrote each specification from the article and the file list.
It marked a specification as done only when the cells and conditions matched the article, and as needing review otherwise.
Each specification also states its split unit.
The unit \textit{condition} means that the experiment holds enough condition groups to be divided by condition group.
The unit \textit{experiment} means that the experiment must stay whole on one side of a split.
The unit \textit{none} means that the experiment cannot be divided by condition group (Table~\ref{tab:content}).
Of the 160 such specifications, 85 hold one cell and 52 hold one condition group with several cells.
Another 19 hold two to four conditions and, where stated, at most four cells in all.
The remaining 4 hold one condition with no stated number of cells.

\begin{figure*}[t]
\centering
\includegraphics[width=\textwidth]{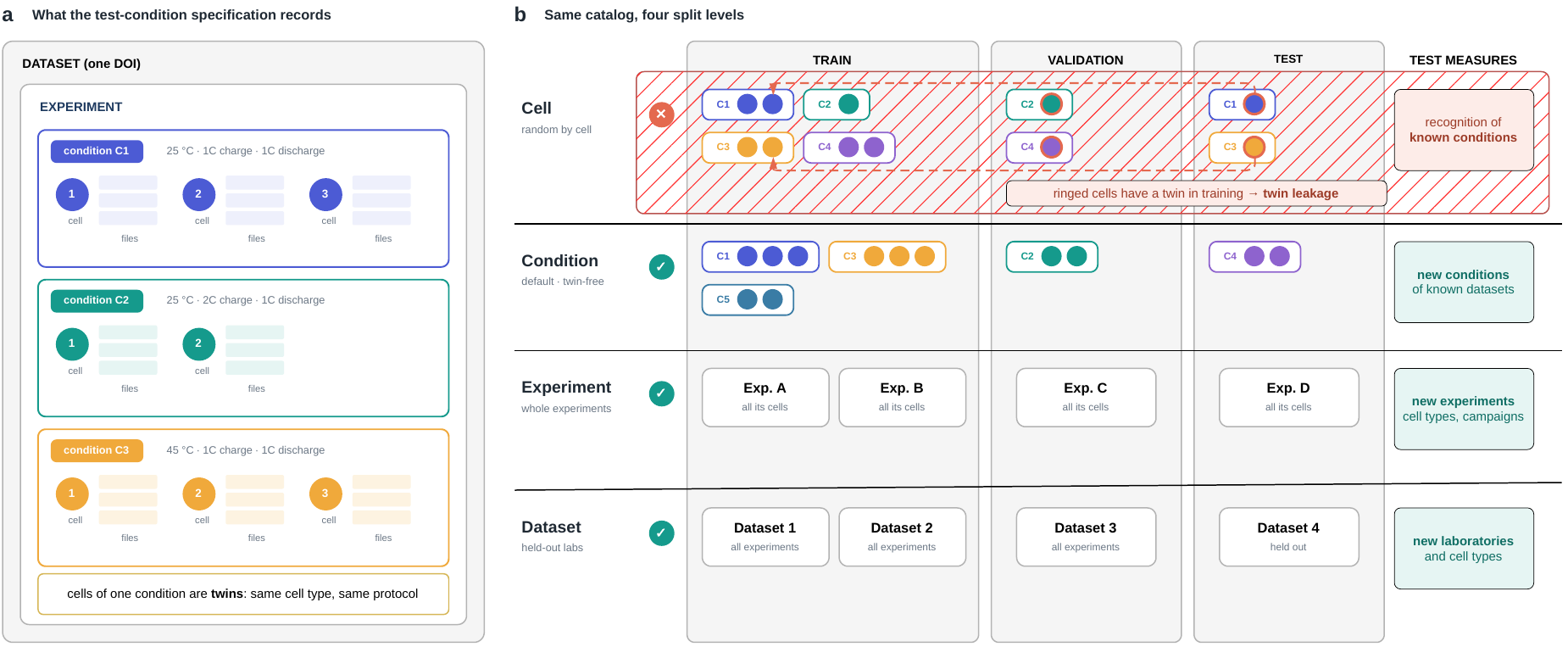}
\caption{Test conditions and split levels.
(a) The test-condition specification of an experiment assigns each file to a cell and each cell to a condition group.
Cells of the same condition group are twins.
(b) The same experiments divided at the four levels of the split tools.
Each level matches a different claim.
A random split by cell places twins of test cells in training.
It tests new cells under known conditions.
When a claim of generalization to new conditions must be made, a split by cell overstates it, because the test includes conditions seen in training.
A split by condition group tests new conditions of known datasets.
A split by experiment tests new experiments.
A split by dataset tests new datasets.
The conditions, experiments and datasets shown are illustrative.}
\label{fig:twins}
\end{figure*}

Cells of the same campaign tested under the same condition form a condition group, and they are twins (Fig.~\ref{fig:twins}a).
Each specification records the condition groups of one experiment.
No condition recurs with different cells across the experiments of a dataset or across datasets (Technical Validation), so these groups are the condition groups of the campaign.
Some experiments hold the same physical cells as another experiment, measured with another test or published again at a later stage, in the same or in another dataset.
The specification then names the other experiment in the field \texttt{same\_cells\_as}.
It states whether the cells match by identifier or by condition, or only as whole experiments.
Once every cell has a condition group, the exposure of a split can be read from its file lists.
A split that keeps every condition group on one side has no exposure.
The split tools build such splits and measure the exposure of any other split.
The leakage effect, the change in test error that the twins cause, depends on the data and on the model.
The leakage effect is measured by training models.

\subsection{Split tools}\label{subsec:splits}

The split tools rest on the granularity of the metadata.
The specification links every raw file to a cell and every cell to a condition group.
The catalog also records the experiment and the dataset of every file.
Each file therefore sits in a chain of groups: cell, condition group, experiment and dataset.
A split can use any link of this chain as its unit (Fig.~\ref{fig:twins}b).
Without the mapping from files to cells and conditions, a split has no exposure only if it keeps whole experiments or whole datasets on one side.
With the mapping, a split can divide an experiment and still keep every condition group on one side.

Within one experiment, a deterministic planner divides the files into training, validation and test sets by the following rules, in order of priority.
\begin{enumerate}
  \item A file is never divided.
  \item All files of one cell stay together.
        The planner reads the cell of each file from the specification.
        Where an experiment has no specification, it falls back on a cell column inside the file or on the file name.
  \item All cells of one condition group stay together, wherever the specification allows it.
        Files whose cell cannot be determined are treated as independent units and flagged.
  \item The sizes of the sets follow the target ratios as closely as possible.
        The planner searches all assignments for small numbers of units and uses a local search with moves and swaps for larger numbers (Table~\ref{tab:settings}).
  \item Among the assignments close to the best ratio, the planner prefers those that keep rare cases in the training set.
        Rare cases are units with an experiment type or a file name token that few other units share.
\end{enumerate}

Across experiments, the user chooses the unit of the split.
Each unit tests a different claim.
\begin{itemize}
  \item \textbf{Cell.} Twins may fall on different sides. The test measures new cells under known conditions.
  \item \textbf{Condition group.} Every condition group stays on one side. The test measures new conditions of known experiments.
  \item \textbf{Experiment.} Whole experiments stay on one side. The test measures new experiments.
  \item \textbf{Dataset.} Whole datasets stay on one side. The test measures new datasets.
\end{itemize}
Experiments whose specification requires it are always kept whole.
Experiments linked by \texttt{same\_cells\_as} always fall on the same side, at every level.
The tools refuse a placement by the user or by an agent that separates them.
The same units apply to K-fold cross-validation.
A coarser unit also removes coverage from training.
Its error can therefore overstate the error on new cells under known conditions.
Holding out whole datasets is common practice in other fields, where models are tested on held-out sites, groups or datasets~\cite{Zech2018,Roberts2017,Meredig2018}.
In the companion study, holding out whole sources gave errors of the same order as those of benchmark models on datasets they had never seen, much closer than splits of the datasets seen in training.

The same metadata let the tools audit any split, including a split made outside the catalog.
The audit takes an assignment of files, experiments or datasets to the sets.
It maps every file to its cell and condition through the specifications, and counts a cell shared by linked experiments once.
It then reports the cells that appear on several sides, the exposure of the validation and test sets, the datasets present in training and the datasets that cite the same DOI as a training dataset.
It also warns when one dataset supplies a large share of the test cells.
From these results it states what the test set measures.
The audit measures exposure.

\subsection{Access to the catalog}\label{subsec:access}

The catalog comes with a Python application that runs on the desktop or as a web application.
In the application, users filter the experiments by any metadata field, read a summary page for each dataset, convert files with the engine, build splits and read the documentation.

For programs and AI agents, the catalog provides a graph that links every experiment to its metadata values.
The similarity of two experiments is a weighted Jaccard similarity over these values.
A Model Context Protocol server gives AI agents a set of tools on the catalog.
With these tools an agent can search experiments by metadata, list the cells and conditions of an experiment, find similar experiments, check whether a set of experiments can be split without twin leakage, build a split and audit an existing split.

\section{Data Records}\label{sec:data_records}

The catalog is deposited in Zenodo~\cite{redoxhub2026}.
The record holds the catalog itself, with the metadata, the parsers, the test-condition specifications and the validation evidence, together with the code of the conversion engine.
The raw files stay in their original repositories.
Users download them from the link and DOI given in the catalog and convert them with the parser of each experiment.

\begin{figure*}[t]
\centering
\includegraphics[width=\textwidth]{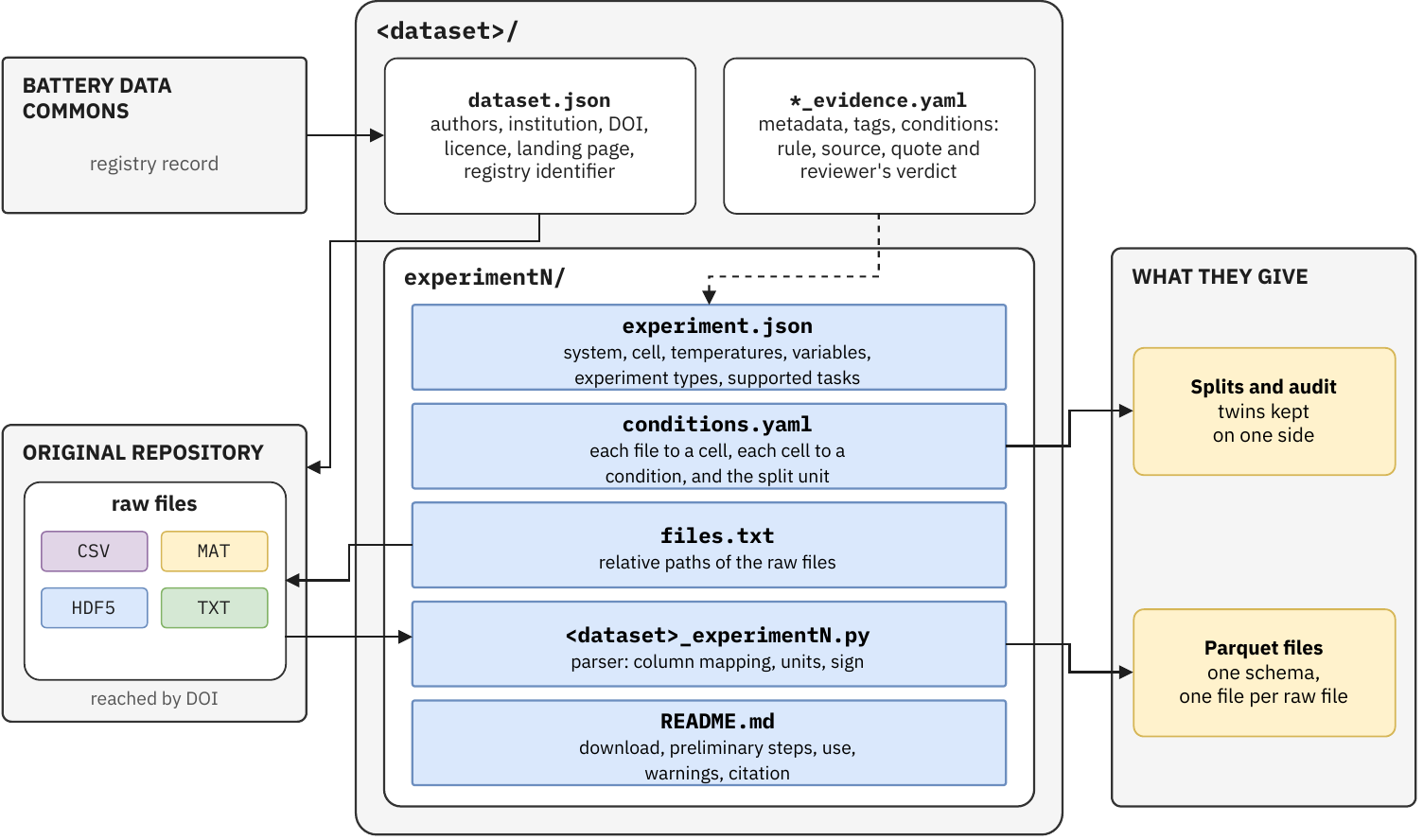}
\caption{Structure of the catalog.
Each dataset folder holds the dataset record and the evidence files of the validation.
Each experiment folder holds the experiment record, the test-condition specification, the list of raw files, the parser and the README.
The dataset record links the dataset to its original repository by its DOI and to the Battery Data Commons registry by its identifier.
The file list names the raw files that the parser reads.
The parser writes the converted files, and the test-condition specification gives the groups of twins that the split tools use.
The evidence files record the checks of the records.}
\label{fig:records}
\end{figure*}

The catalog has one folder per dataset, with one subfolder per experiment (Fig.~\ref{fig:records}).
The files of an experiment point to the raw files in the original repository, and the dataset record points to the repository by its DOI.

Table~\ref{tab:content} lists the files and their number.

\textbf{Dataset record} (\texttt{dataset.json}).
It holds the identifier of the dataset, its authors and institution, its DOI, its licence and the address of its landing page.
Where the Battery Data Commons registry indexes the dataset, it also holds the identifier of the registry.

\textbf{Experiment record} (\texttt{experiment.json}).
It holds the identifier and tag of the experiment.
It describes the system by its level, topology, number of cells, module type, configuration and nominal capacity.
It describes the cell by its model, form factor, chemistry and nominal capacity in Ah.
It lists the test temperatures in degrees Celsius, the measured variables under their standard names, the experiment types and the supported tasks.
Optional fields record the outcome of the validation.
The field \texttt{unreferenced} lists the values that no source states.
The field \texttt{cells\_not\_in\_paper} gives the number of cells found in the files beyond those stated in the article.

\textbf{Parser} (\texttt{<dataset>\_experimentN.py}).
It is a Python module with the interface described in Methods.
Experiments without openly accessible files have no parser or no specification and are described by their metadata only.

\textbf{Test-condition specification} (\texttt{conditions.yaml}).
It is a YAML file.
It holds the source of the conditions, the conditions with their parameters and number of cells, the mapping from file paths to cells and conditions, and the split unit.

\textbf{File list} (\texttt{files.txt}).
It holds the relative paths of the raw files of the experiment, as they appear after download and extraction.
The mapping of the specification refers to these paths.

\textbf{README} (\texttt{README.md}).
It says how to download the raw data, which preliminary steps to run, how to use the experiment in the engine, what the parser covers and skips, and how the repository asks users to cite the dataset.
Users of a dataset should cite the original work.

\textbf{Validation evidence} (\texttt{metadata\_evidence.yaml}, \texttt{tags\_evidence.yaml} and \texttt{conditions\_evidence.yaml}).
For every metadata value, experiment type, task tag and specification, these files give the result of the automatic check and the verdict of the reviewer.
The result of a check names the rule, the source file, the page, the line and the verbatim quote.
Technical Validation describes them.

\subsection{Content of the catalog}\label{subsec:content}

Table~\ref{tab:content} also summarises the content of the catalog.
Cell counts are given by system level and are not summed.
A module or a pack counts its own cells, and experiments differ in what they report.
Table~\ref{tab:content} also gives the experiments by chemistry and form factor, and Table~\ref{tab:vocab} gives them by experiment type and supported task.
Values that no source states are flagged as unreferenced.

For 235 experiments, the specification maps the files to cells and groups the cells by condition.
Table~\ref{tab:twins} gives the prevalence of twins in these experiments.
The counts use the cells found by applying each specification to its file list.
Most experiments that can be divided by condition group hold twins.
In these experiments, most cells have at least one twin, so a random split by cell at the default ratios is expected to give most test cells a twin in training.
Experiments kept whole are mostly a single condition group.
A typical condition group with twins holds a few cells, and some hold many more.

\begin{table}[ht]
\centering
\caption{Content of the catalog. Cell counts are given by system level and are not summed.}\label{tab:content}
\footnotesize
\begin{tabular}{lr|lr}
\toprule
Item & Count & Item & Count \\
\midrule
\textit{Datasets} &  & \textit{Files} &  \\
Datasets & 260 & \texttt{dataset.json} & 260 \\
\quad with a DOI & 248 & \texttt{metadata\_evidence.yaml} & 260 \\
\quad with a registry identifier & 145 & \texttt{tags\_evidence.yaml} & 260 \\
\textit{Experiments} &  & \texttt{conditions\_evidence.yaml} & 255 \\
Experiments & 441 & \texttt{experiment.json} & 441 \\
\quad without a parser & 5 & Parser & 436 \\
\quad without a specification & 7 & \texttt{conditions.yaml} & 434 \\
\quad no stated number of cells & 36 & \texttt{files.txt} & 434 \\
\quad no stated chemistry & 43 & \texttt{README.md} & 441 \\
\quad no stated form factor & 58 & \textit{Chemistry} &  \\
By system level: cell & 362 & NMC & 151 \\
\quad module & 38 & LFP & 82 \\
\quad pack & 33 & NCA & 63 \\
\quad group & 8 & LCO & 39 \\
\textit{Cells by system level} &  & NFM & 13 \\
Cell & 14,436 & LMO & 12 \\
Module & 18,886 & Na-ion & 8 \\
Pack & 9,136 & Other and blends & 30 \\
Group & 4,210 & Not stated & 43 \\
\textit{Specifications by split unit} &  & \textit{Form factor} &  \\
Condition & 172 & 18650 & 123 \\
Experiment & 102 & Pouch & 92 \\
None & 160 & 21700 & 56 \\
\quad one cell & 85 & Prismatic & 51 \\
\quad one condition, several cells & 52 & Coin & 28 \\
\quad two to four conditions & 19 & Cylindrical, other & 19 \\
\quad cells not stated & 4 & 26650 & 12 \\
\textit{Parsers} &  & Other & 2 \\
Parsers & 436 & Not stated & 58 \\
\quad with an EIS column mapping & 82 &  &  \\
\quad declaring a fixed current sign & 23 &  &  \\
\quad declaring a synthetic test time & 108 &  &  \\
Distinct standard variable names & 567 &  &  \\
\bottomrule
\end{tabular}
\end{table}

\begin{table}[ht]
\centering
\caption{Twins in the catalog, by split unit of the specification. Cells are those found by applying the mapping of each specification to its file list. A condition group with two or more cells holds twins. One experiment whose files hold charging sessions rather than cells is left out, and so are specifications with the split unit \textit{none}, which declare no grouping by condition.}\label{tab:twins}
\footnotesize
\begin{tabular}{lrr}
\toprule
 & Condition & Experiment \\
\midrule
Specifications & 171 & 102 \\
\quad with cells found in the files & 170 & 65 \\
\quad with at least one condition group of twins & 129 & 64 \\
Condition groups & 2,906 & 85 \\
\quad with twins & 1,276 & 77 \\
Cells & 7,298 & 960 \\
\quad with at least one twin & 5,668 & 952 \\
Cells per condition group with twins, median (quartiles) & 3 (2--4) & 4 (3--8) \\
Largest condition group & 104 & 194 \\
\bottomrule
\end{tabular}
\end{table}

\section{Technical Validation}\label{sec:validation}

Everything the agent wrote was checked in successive steps.
First, deterministic scripts compared each output with the documents of the data authors.
Then an author reviewed every entry that the scripts did not confirm.
Finally, the verdicts were written back into the catalog.
No verdict was written by the agent.
The result of every check is stored in the evidence files of each dataset (Data Records), so that each check can be rerun and traced to its source.

\subsection{Sources}\label{subsec:val_sources}

The checks read only texts published by the data authors.
These are the articles converted to plain text, the descriptions on the repository pages, the README and data description files shipped with the data, and the names of the raw files.
The READMEs of the catalog are never read, because the agent wrote them.
The plain texts were checked against their PDFs by converting each PDF again and comparing the words (Table~\ref{tab:val_metadata}).
The texts that differ more than by layout were tracked.

\begin{table}[ht]
\centering
\caption{Validation of the sources and of the metadata values. Empty fields are not counted.}\label{tab:val_metadata}
\footnotesize
\setlength{\tabcolsep}{2.4pt}
\begin{tabular}{lrrrrrrrr}
\toprule
\multicolumn{9}{l}{\textit{Plain texts of the articles against their PDFs (datasets)}} \\
Identical & \multicolumn{8}{r}{82} \\
Identical except whitespace & \multicolumn{8}{r}{12} \\
Same words in another layout & \multicolumn{8}{r}{63} \\
Differ more & \multicolumn{8}{r}{10} \\
No article & \multicolumn{8}{r}{93} \\
\midrule
Review of the values & Cells & Capacity & Chem. & Form & Model & Config. & Temp. & Total \\
\midrule
Confirmed by the script & 154 & 224 & 265 & 216 & 282 & 23 & 364 & 1,528 \\
Confirmed by the reviewer & 151 & 62 & 27 & 35 & 16 & 23 & 122 & 436 \\
Corrected by the reviewer & 8 & 5 & 4 & 5 & 6 & 6 & 4 & 38 \\
In no available source & 28 & 17 & 4 & 7 & 14 & 3 & 23 & 96 \\
Total & 341 & 308 & 300 & 263 & 318 & 55 & 513 & 2,098 \\
Confirmed (\%) & 89.4 & 92.9 & 97.3 & 95.4 & 93.7 & 83.6 & 94.7 & 93.6 \\
\midrule
\multicolumn{9}{l}{\textit{Automatic matches accepted by the reviewer}} \\
Strict rule & \multicolumn{8}{r}{1,463 of 1,490 (98.2\%)} \\
Loose rule & \multicolumn{8}{r}{65 of 80 (81.3\%)} \\
All & \multicolumn{8}{r}{1,528 of 1,570 (97.3\%)} \\
\midrule
\multicolumn{9}{l}{\textit{Where the reviewer found the values confirmed or corrected by hand (of which corrected)}} \\
File names & \multicolumn{8}{r}{113 (2)} \\
Stored text, quote not verbatim & \multicolumn{8}{r}{106 (7)} \\
Stored text, quote verbatim & \multicolumn{8}{r}{76 (11)} \\
Third-party source, such as a datasheet & \multicolumn{8}{r}{56 (4)} \\
Repository page & \multicolumn{8}{r}{51 (2)} \\
Data file & \multicolumn{8}{r}{38 (1)} \\
No source recorded & \multicolumn{8}{r}{34 (11)} \\
Total & \multicolumn{8}{r}{474 (38)} \\
\bottomrule
\end{tabular}
\end{table}

\subsection{Metadata}\label{subsec:val_metadata}

The check covers the following fields of the experiment records: the number of cells, the nominal capacity, the chemistry, the form factor, the cell model, the module configuration and the test temperatures.
Each distinct value of a field within a dataset was checked once.

A script based on regular expressions, with no language model, searched the sources for each value.
A strict rule matches, for example, a number with its unit next to the word capacity, or a temperature with a degree sign.
A loose rule matches, for example, a table row whose unit appears only in the header.
For every match, the script recorded the source file, the page, the line and the verbatim quote.
An author then reviewed every value.
A match was accepted only when its quote stated the value.
Every other value was searched by hand in the sources and recorded with a verdict, a quote and its source.

Of the values checked, 93.6\% were confirmed, 38 were corrected and 96 are stated in no available source (Table~\ref{tab:val_metadata}).
The corrected values are written into the experiment records.
The evidence files keep the original value of the agent.
Values stated in no source were kept and flagged in the field \texttt{unreferenced}.
The application marks them as not referenced.
The same table gives the share of the automatic matches that the reviewer accepted.
This share measures the precision of the search script.
It also gives where the reviewer found the values that the script did not locate.

\subsection{Experiment types}\label{subsec:val_types}

Each experiment type has a list of keywords.
For example, the keywords of \textit{Pulse} include HPPC, GITT and DCIR.
The keywords of \textit{Drive Cycle} include UDDS, WLTP and driving profile.
A type tag was confirmed automatically when one of its keywords occurs in a source, outside the reference list of the article.
The reviewer checked every other tag in the sources.
Tags that describe another test were removed.
For example, \textit{Fast Charge} was removed where the cells were charged at low rates.
Tags that no source names were kept and are listed in the evidence files.
Table~\ref{tab:val_tags} gives the outcome by type.

\begin{table}[ht]
\centering
\caption{Review of the experiment types and of the task tags. Keyword: confirmed by a keyword in a source. Rule: confirmed by the rule of Table~\ref{tab:vocab}. Rev.: confirmed by the reviewer. Rem.: wrong and removed. Kept: named by no source and kept.}\label{tab:val_tags}
\footnotesize
\begin{tabular}{lrrrr|lrrr}
\toprule
Type & Keyword & Rev. & Rem. & Kept & Task & Rule & Rev. & Rem. \\
\midrule
Cycling & 264 & 24 & 0 & 0 & SoC & 264 & 0 & 5 \\
Pulse & 122 & 8 & 1 & 10 & SoH & 222 & 2 & 5 \\
Drive Cycle & 87 & 11 & 1 & 2 & SoE & 170 & 0 & 0 \\
EIS & 87 & 0 & 0 & 1 & TE & 148 & 0 & 5 \\
OCV & 80 & 5 & 1 & 2 & SoP & 109 & 0 & 2 \\
Field Data & 30 & 5 & 0 & 0 & RUL & 101 & 2 & 0 \\
Fast Charge & 24 & 7 & 2 & 3 & EoL & 86 & 2 & 0 \\
Abuse Test & 25 & 0 & 0 & 3 & KPD & 47 & 0 & 0 \\
Calendar Ageing & 24 & 1 & 0 & 0 & TR & 36 & 0 & 0 \\
ARC & 14 & 0 & 0 & 0 & AD & 25 & 1 & 3 \\
MCC & 6 & 2 & 4 & 0 &  &  &  &  \\
\midrule
Total & 763 & 63 & 9 & 21 & Total & 1,208 & 7 & 20 \\
\bottomrule
\end{tabular}
\end{table}

\subsection{Task tags}\label{subsec:val_tasks}

Task tags were checked against the rule of Table~\ref{tab:vocab}.
Only experiment types confirmed in the previous step count for this rule.
The reviewer accepted the tags that pass the rule and reviewed every other tag.
Tags were removed where the data cannot support the task.
For example, SoC was removed from experiments without a current channel or a load test, and TE was removed from experiments with calorimetry only.
Table~\ref{tab:val_tags} gives the outcome by task.
This check tests the consistency of each tag with the measured variables and the experiment types.

\subsection{Conversion code}\label{subsec:val_conversion}

Each parser reads the raw format, maps the raw columns to standard names, converts the units and sets the sign of the current with the shared function.
The engine then checks the sign again and can resample the data.
Test suites check the mapping, the units, the sign and the engine without the raw files.

The first test runs the shared code on synthetic data (Table~\ref{tab:val_conversion}).
It builds seeded cycling profiles with constant-current and constant-voltage charge, rest, constant-current discharge and pulses.
The profiles span a range of nominal capacities and the voltage windows of NMC, LFP and LTO cells.
They pass through the sign function and the engine, with and without resampling.
Plausibility checks then test the voltage range, the peak C-rate, the discharged charge, the capacity column, the monotonicity of time, the temperature range and the share of missing values.
Each case was run with a set of random seeds.
The clean profiles raised no false alarm and kept their sign.
The test found a bug in the sign function, which skipped the check when the voltage held a missing value.
The bug is fixed.
The check of the engine had already corrected the sign in the converted files.

\begin{table}[ht]
\centering
\caption{Tests of the conversion code.}\label{tab:val_conversion}
\footnotesize
\begin{tabularx}{\textwidth}{Xlr}
\toprule
\multicolumn{3}{l}{\textit{Shared code on synthetic profiles, with 100 seeds per case}} \\
Case & Expected & Runs as expected \\
\midrule
Clean profiles & no flag, sign kept & 100 of 100 \\
Current sign flipped, also with missing voltage values & sign corrected & 100 of 100 \\
Current, voltage or capacity scaled by 1000 & flagged & 100 of 100 \\
Time scaled by 1000, reset or reversed over a segment & flagged & 100 of 100 \\
Temperature in kelvin, burst of missing voltage values, voltage and current swapped & flagged & 100 of 100 \\
Fixed sign declared by the parser, voltage falling on charge & sign kept & 100 of 100 \\
\midrule
\multicolumn{3}{l}{\textit{Static test of the parsers}} \\
Item & & Count \\
\midrule
Parsers read & & 436 \\
Raw columns whose name states a non-standard unit & & 189 \\
Parsers that pass every check & & 416 \\
Parsers that write a current without the shared sign call & & 19 \\
Parsers with a unit to check on a raw file & & 1 \\
Parsers fixed after the first run of the test & & 7 \\
\quad of which a current in mA passed as amperes & & 1 \\
\quad of which a unit or a standard name corrected & & 6 \\
\bottomrule
\end{tabularx}
\end{table}

The second test reads the source code of every parser and opens no data file (Table~\ref{tab:val_conversion}).
A raw column whose name states a unit other than the standard unit, such as mA, mAh or minutes, must have its conversion factor in the parser.
No standard name may keep a non-standard unit or a typing error.
A parser that writes a current must call the shared sign function or declare a fixed sign.
The check of the units finds a parser that never converts a unit.
The parsers without the sign call still produce standard output, because the engine checks the sign of each of their files.
The first run of this test found errors in several parsers, which were fixed.
One parser had copied a current logged in mA as amperes.

For 115 datasets, an author converted randomly chosen files and inspected the output by hand.
For the other datasets, the agent converted a sample of files and refined the parser until every sampled file converted without error.

The conversion was then tested on real files (Table~\ref{tab:val_real}).
A script drew ten datasets at random with a fixed seed, stratified by file format and by system level.
It drew three datasets with text files, two with spreadsheets, two with MATLAB files, two with other formats and one with module, pack or field data.
Every file of every experiment of these datasets was converted by its parser through the engine, at its native sampling and resampled to 1\,Hz.
For the largest dataset, a quarter of its files were converted.
Three groups of rules checked the output.
The first compares the converted data with the test conditions stated for the file: voltage limits, currents and C-rates, and ambient temperature.
The second tests physical plausibility with the checks used on the synthetic profiles.
Impedance spectra are checked instead for the consistency of the logged impedance.
The third compares the resampled data with the native data: the time grid, the range of each signal and the charge integrated over time.
Known errors were then planted in the converted output of each file, as in the synthetic test, and the rules had to flag them.
A planted error was counted only where a rule able to see it applied to the file.

The parsers converted every file that holds battery data.
The converted data met every test condition stated for their files.
The plausibility rules flagged a few files.
Some hold voltages near zero or outside the range of the chemistry.
Others hold extreme temperatures, missing values or time that runs backwards.
These values come from the source files.
The parsers keep them as logged, and the README of each experiment lists them.
Resampling kept every signal within its native range and the integrated charge within 2\% of the native value.
The rules flagged every planted error that one of them could detect.
A first pass on up to three files per dataset, resampled to 10\,Hz, gave the same outcome.
The script and its results are released with the catalog, and the same check runs on any converted file.

\begin{table}[ht]
\centering
\caption{Conversion of real files, every file of ten datasets drawn at random (a quarter of the files for \texttt{mcmaster-7}). Files: files converted out of the files that the parser converts, among those checked. Conditions: checks of the converted data against the voltage limits, currents, C-rates and temperature stated for the file. Resampling: checks of the 1\,Hz output against the native output. Planted: errors flagged out of errors planted where a rule must detect them, that is, where the error crosses a bound that the clean file respects. A dash means that no check applies, for lack of a stated value, a measured time or the signal concerned.}\label{tab:val_real}
\footnotesize
\begin{tabularx}{\textwidth}{ll>{\raggedright\arraybackslash}Xrrrr}
\toprule
Dataset & Format & Cells, tests & Files & Conditions & Resampling & Planted \\
\midrule
\texttt{tub} & csv & NMC, drive cycles & 180 of 180 & -- & 540 of 540 & 1260 of 1260 \\
\texttt{hkust} & csv & cycling, per cycle & 5 of 5 & 5 of 5 & -- & -- \\
\texttt{tao2} & csv & NMC, fast charge, features & 32 of 32 & 32 of 32 & -- & 64 of 64 \\
\texttt{snl4} & xlsx, txt & LCO, LFP, NCA, NMC; cycling, abuse, EIS & 374 of 374 & 200 of 200 & -- & 1640 of 1640 \\
\texttt{cogswell} & xlsx & NMC, Na-ion; cycling & 6 of 6 & 6 of 6 & 18 of 18 & 36 of 36 \\
\texttt{mcmaster-7} & mat & NMC, cycling, OCV, HPPC & 891 of 891 & -- & 2663 of 2663 & 5757 of 5757 \\
\texttt{trandem} & mat & LCO, cycling & 5 of 5 & 10 of 10 & 15 of 15 & 20 of 20 \\
\texttt{clausthal2} & parquet & NMC, nail penetration & 36 of 36 & 18 of 18 & 72 of 72 & 36 of 36 \\
\texttt{tum9} & EXO & NMC, LFP, Na-ion; calorimetry & 6 of 6 & -- & 12 of 12 & -- \\
\texttt{kyushu} & xlsx & NiMH pack, satellite & 4 of 4 & -- & -- & 16 of 16 \\
\midrule
Total & & & 1539 of 1539 & 271 of 271 & 3320 of 3320 & 8829 of 8829 \\
\bottomrule
\end{tabularx}
\end{table}

\subsection{Test conditions}\label{subsec:val_conditions}

The split tools derive their splits from the test-condition specifications.
Each specification was therefore checked, whatever status the agent had given it.
A specific script runs the following checks.
\begin{itemize}
  \item \textbf{Mapping.} Every file maps to exactly one cell, and every cell maps to one declared condition.
  \item \textbf{Cells.} The number of cells found in the files is compared with the number of cells of the experiment record, a value checked in the metadata step.
  \item \textbf{Parameters.} Each parameter of each condition, such as the temperature, the rates, the window of state of charge and the voltage limits, is searched in the sources and in the file names.
\end{itemize}
Table~\ref{tab:val_conditions} gives the parameters found.

All specifications with the split unit \textit{condition} were reviewed, because only their labels enter a split by condition group (Table~\ref{tab:val_conditions}).
Some passed every check after the agent had marked them as done.
The reviewer confirmed the others against the articles.
The review found no wrong specification among the 172.
The same table compares the cells in the files with the cells in the articles for the same specifications.
Where the files hold fewer cells, the authors released a subset.
Where the files hold more cells, the experiment record carries the field \texttt{cells\_not\_in\_paper}.
In some of these experiments, repeated tests of one physical cell were logged under different identifiers.
Their condition labels are right, but a split by cell there may still place one physical cell on both sides.

The checks above confirm the conditions and their parameters.
They do not confirm that each file belongs to its cell and each cell to its condition.
A wrong assignment could hide twins, so scripts checked the assignments separately (Table~\ref{tab:val_assignments}).
The first script searches the path of each file for the identifier of its cell.
Where the path does not name the cell, for example because the authors numbered the files differently, the assignment rests on the mapping of the specification.
The second script covers the conditions with two or more cells, because only these hold twins.
It compares our grouping of the cells with what the data authors state in their tables, data fields, folder names and file names.
A table or a folder label confirms a condition when all its cells carry the same statement and no other condition carries it.
A file name confirms a condition when it holds the values of that condition.
As a control, the comparisons with file names and with table values were repeated with wrong labels, and they confirmed none.

The scripts confirmed most of these conditions and found no wrong assignment among them.
The conditions they did not confirm fall into two groups.
The first group is one experiment on zinc-ion cells, \texttt{batterylife} experiment~5.
No source states which of its cells are replicates, so its conditions were inferred from the numbers in the file names.
The second group was read and explained one condition at a time.
In most of these conditions, a merged group, a misplaced file or an incomplete list prevents the confirmation, and no twins are separated.
One case stays open in \texttt{batterylife} experiment~3, where the code of the authors groups one cell with cells cycled at a different current.
We recommend keeping each of these two experiments whole, on one side of any split.
This check measures the agreement with the statements of the data authors.
It cannot detect an error in their own files.

In the application, files without a verified condition label are shown in amber on the engine page and on the page of split assignment.
Users can leave them out.
After the review, only files that match no declared condition remain flagged.

Twins were also searched beyond the experiment (Table~\ref{tab:val_conditions}).
Within each dataset, the conditions of experiments with the same cell type were compared after normalising their written parameters.
The same comparison was run across datasets for every cell type found in more than one dataset.
No condition recurs with different cells.
Where a condition recurs, the two experiments hold the same cells, measured with another test or published as a later part of the same study.
These experiments are linked by \texttt{same\_cells\_as} wherever both can enter the same task.
Experiments that hold only impedance spectra of cells cycled in another experiment are named in the notes of their specification.

\begin{table}[ht]
\centering
\caption{Validation of the test-condition specifications.}\label{tab:val_conditions}
\footnotesize
\begin{tabular}{lr}
\toprule
\multicolumn{2}{l}{\textit{Parameters of the conditions}} \\
In all specifications & 4,930 \\
Found in the sources & 3,826 \\
\quad of which only in the file names & 95 \\
\midrule
\multicolumn{2}{l}{\textit{Review of the specifications with the split unit condition}} \\
Confirmed automatically & 82 \\
Confirmed by the reviewer: more cells in the files than in the article & 29 \\
Confirmed by the reviewer: marked by the agent as needing review & 29 \\
Confirmed by the reviewer: parameters not all found & 32 \\
Wrong & 0 \\
Total & 172 \\
\midrule
\multicolumn{2}{l}{\textit{Cells in the files against cells in the article, same specifications}} \\
Same number & 119 \\
Fewer cells in the files & 12 \\
More cells in the files & 29 \\
Not compared, no number in the experiment record & 12 \\
\midrule
\multicolumn{2}{l}{\textit{Conditions compared across experiments and datasets, same cell type}} \\
Groups of experiments within one dataset & 36 \\
\quad no condition recurs & 26 \\
\quad no test parameters stated, one unit per experiment & 2 \\
\quad condition recurs, same cells under another test or stage & 8 \\
Cell types found in more than one dataset & 20 \\
\quad condition recurs, same cells in a later record & 1 \\
Condition recurring with different cells & 0 \\
Groups of experiments linked by \texttt{same\_cells\_as} & 5 \\
\bottomrule
\end{tabular}
\end{table}

\begin{table}[ht]
\centering
\caption{Check of the assignments, in the specifications with the split unit \textit{condition}. Each condition is counted once, under the first line that applies. The conditions include five of the experiment left out of Table~\ref{tab:twins}.}\label{tab:val_assignments}
\footnotesize
\begin{tabular}{lrr}
\toprule
 & Number & Share \\
\midrule
\multicolumn{3}{l}{\textit{Files assigned to a cell}} \\
Cell identifier found in the path & 149,841 & 98.5\% \\
Cell identifier not in the path, assigned by the specification & 1,687 & 1.1\% \\
File of a whole group, without a cell & 621 & 0.4\% \\
Total & 152,149 & 100\% \\
\midrule
\multicolumn{3}{l}{\textit{Conditions with two or more cells}} \\
Confirmed by the scripts & 1,218 & 95.1\% \\
\quad by a table, a list or a data field of the authors & 576 & 45.0\% \\
\quad by the values in the file names & 204 & 15.9\% \\
\quad by a label of the authors in the path & 409 & 31.9\% \\
\quad by a word in the file names only & 29 & 2.3\% \\
Inferred from the numbers in the file names & 54 & 4.2\% \\
Explained one by one & 9 & 0.7\% \\
Total & 1,281 & 100\% \\
\bottomrule
\end{tabular}
\end{table}

\section{Usage Notes}\label{sec:usage}

\subsection{Finding data}\label{subsec:usage_finding}
In the application, users select experiments by any metadata field.
The fields include the chemistry, the form factor, the nominal capacity, the system level, the test temperature, the experiment type, the supported task, the measured variables, the licence and the institution.
An AI agent can select experiments in the same way through the Model Context Protocol server.
The page of each dataset shows the README of each experiment, its column mapping, its test conditions and the flags of the validation.
Before using a dataset, users should read the warnings of each README, which state what the parser covers and what it skips.

\subsection{Converting data}\label{subsec:usage_converting}
Users download the raw files from the repository named in the README and run any preliminary step that the README lists.
The engine then converts them, from the application or from the command line.
The check of the Technical Validation can be run on converted files, to compare them with physical limits and with the stated test conditions.
The user guide in the Zenodo record gives the commands.
The engine writes one Parquet file per raw file, which any Parquet reader can open.
Users choose whether to resample and at which frequency.
They can also choose the labels of the Battery Data Format instead of the standard names of the catalog.

Resampling inflates data logged at low rates.
Field data and other slowly sampled logs should be converted at their native sampling or at a matching frequency.
Missing values at the start or end of a channel mean that the channel was not recorded there.
They are not errors of the conversion.

\subsection{Splitting data}\label{subsec:usage_splitting}
The level of a split should match the claim.
A split by cell tests new cells under known conditions.
It suits uses such as new cells of a known type under a known duty cycle.
It does not test generalization to new conditions, because twins of most test cells are then in training.
A claim about new conditions needs a split by condition group.
A claim about new experiments or new datasets needs a split by experiment or by dataset.
A coarser split also removes coverage from training, so its error can overstate the error on new cells under known conditions.
We recommend stating the claim, choosing the level that matches it and reporting the exposure of every split.
For a split made elsewhere, the audit gives the exposure.

The split tools write the converted files of each set into its own folder, with a manifest of the assignment.
The folders can be read as one table, with the set as a column.
A manifest can be applied again to reproduce a split, or shared so that others test on the same cells.

\subsection{Flags and scope of the records}\label{subsec:usage_limits}
\begin{itemize}
  \item \textbf{Unreferenced values.} Values listed under \texttt{unreferenced} in an experiment record, and experiment types that no source names, are not confirmed by any source.
  \item \textbf{Cells not in the article.} In the experiments flagged with \texttt{cells\_not\_in\_paper}, some files may hold repeated tests of one physical cell under different identifiers. A split by cell there may place one cell on both sides. To keep every test of one physical cell on one side, split these experiments by experiment.
  \item \textbf{Same cells in several experiments.} Experiments linked by \texttt{same\_cells\_as} hold the same physical cells. The split tools keep them on one side. A split made elsewhere must do the same, and the audit reports it when it does not.
  \item \textbf{Unverified condition labels.} Files shown in amber in the application match no condition of the specification. Leave them out of splits that rely on condition labels.
  \item \textbf{Inferred conditions.} The condition groups of \texttt{batterylife} experiment~5 were inferred from the file names, and one cell of \texttt{batterylife} experiment~3 may belong to another group. Keep each of these experiments whole, on one side of the split.
  \item \textbf{Synthetic time.} Where a parser declares a synthetic test time, the time follows the order of the samples and carries no physical duration.
  \item \textbf{Supported tasks.} Task tags state what the measured variables and the experiment types allow. They do not state, for example, that the cells reach the end of life.
  \item \textbf{Missing fields.} Some experiments state no number of cells, no chemistry or no form factor, because no source states them (Table~\ref{tab:content}). Field data often lack a nominal capacity per cell.
\end{itemize}

\subsection{Licences and citation}\label{subsec:usage_licences}
Each dataset keeps the licence of its original record, given in \texttt{dataset.json}.
Users must follow it, including any terms that forbid commercial use or derivatives.
Users should cite the original work as given in the README of each experiment, in addition to this catalog.

\subsection{Adding datasets}\label{subsec:usage_adding}
New datasets can be added in the same format with the written workflow in the Zenodo record.
The workflow covers the triage, the inspection of the raw files, the metadata, the parser, the test-condition specification and the test run.
The checks of Technical Validation can then be run again with the scripts.

\section{Code Availability}\label{sec:code}
The code is archived with the catalog in the Zenodo record~\cite{redoxhub2026}.
All the code is released under the GNU Affero General Public License version 3 (AGPL-3.0).
The metadata, the specifications, the validation evidence and the documentation are released under the Creative Commons Attribution 4.0 International licence (CC BY 4.0).
The raw data keep the licences of their original repositories.
The user guide in the same record gives the commands for conversion, splitting and audit at the archived version 1.0.0.
The written rules of the AI agent, including the ingestion workflow, are part of the same record.

\section*{Author contributions}
E.N.\ conceived the structure, built the data extraction pipeline and performed revisions.
F.P.\ and M.R.\ supervised the study and contributed to the design.
W.P.\ and S.A.\ supervised the structure and gave insights on the usability side.

\section*{Competing interests}
W.P.\ and S.A.\ are employees of Infineon Technologies AG.
This work received no funding from Infineon, and the manuscript does not promote any specific product or service.
The authors declare no other competing interests.

\section*{Funding}
This work has received no funding.

\bigskip

\bibliography{sn-bibliography}

@article{fichtner2022,
author = {Fichtner, Maximilian and Edström, Kristina and Ayerbe, Elixabete and Berecibar, Maitane and Bhowmik, Arghya and Castelli, Ivano E. and Clark, Simon and Dominko, Robert and Erakca, Merve and Franco, Alejandro A. and Grimaud, Alexis and Horstmann, Birger and Latz, Arnulf and Lorrmann, Henning and Meeus, Marcel and Narayan, Rekha and Pammer, Frank and Ruhland, Janna and Stein, Helge and Vegge, Tejs and Weil, Marcel},
title = {Rechargeable Batteries of the Future—The State of the Art from a BATTERY 2030+ Perspective},
journal = {Advanced Energy Materials},
volume = {12},
number = {17},
pages = {2102904},
doi = {https://doi.org/10.1002/aenm.202102904},
url = {https://advanced.onlinelibrary.wiley.com/doi/abs/10.1002/aenm.202102904},
eprint = {https://advanced.onlinelibrary.wiley.com/doi/pdf/10.1002/aenm.202102904},
year = {2022}
}

@article{edge2021,
    author = {Edge, Jacqueline S. and O’Kane, Simon and Prosser, Ryan and Kirkaldy, Niall D. and Patel, Anisha N. and Hales, Alastair and Ghosh, Abir and Ai, Weilong and Chen, Jingyi and Yang, Jiang and Li, Shen and Pang, Mei-Chin and Bravo Diaz, Laura and Tomaszewska, Anna and Marzook, M. Waseem and Radhakrishnan, Karthik N. and Wang, Huizhi and Patel, Yatish and Wu, Billy and Offer, Gregory J.},
    title = {Lithium ion battery degradation: what you need to know},
    journal = {Physical Chemistry Chemical Physics},
    volume = {23},
    number = {14},
    pages = {8200-8221},
    year = {2021},
    month = {04},
    issn = {1463-9076},
    doi = {10.1039/d1cp00359c},
    url = {https://doi.org/10.1039/d1cp00359c},
    eprint = {https://pubs.rsc.org/cp/article-pdf/23/14/8200/7746227/d1cp00359c.pdf},
}

@article{ward2022,
title = {Principles of the Battery Data Genome},
journal = {Joule},
volume = {6},
number = {10},
pages = {2253-2271},
year = {2022},
issn = {2542-4351},
doi = {https://doi.org/10.1016/j.joule.2022.08.008},
url = {https://www.sciencedirect.com/science/article/pii/S2542435122004093},
author = {Logan Ward and Susan Babinec and Eric J. Dufek and David A. Howey and Venkatasubramanian Viswanathan and Muratahan Aykol and David A.C. Beck and Benjamin Blaiszik and Bor-Rong Chen and George Crabtree and Simon Clark and Valerio {De Angelis} and Philipp Dechent and Matthieu Dubarry and Erica E. Eggleton and Donal P. Finegan and Ian Foster and Chirranjeevi Balaji Gopal and Patrick K. Herring and Victor W. Hu and Noah H. Paulson and Yuliya Preger and Dirk Uwe-Sauer and Kandler Smith and Seth W. Snyder and Shashank Sripad and Tanvir R. Tanim and Linnette Teo},
}

@article{dosreis2021,
title = {Lithium-ion battery data and where to find it},
journal = {Energy and AI},
volume = {5},
pages = {100081},
year = {2021},
issn = {2666-5468},
doi = {https://doi.org/10.1016/j.egyai.2021.100081},
url = {https://www.sciencedirect.com/science/article/pii/S2666546821000355},
author = {Gonçalo {dos Reis} and Calum Strange and Mohit Yadav and Shawn Li},
}

@ARTICLE{hasib2021,
  author={Hasib, Shahid A. and Islam, S. and Chakrabortty, Ripon K. and Ryan, Michael J. and Saha, D. K. and Ahamed, Md H. and Moyeen, S. I. and Das, Sajal K. and Ali, Md F. and Islam, Md R. and Tasneem, Z. and Badal, Faisal R.},
  journal={IEEE Access}, 
  title={A Comprehensive Review of Available Battery Datasets, RUL Prediction Approaches, and Advanced Battery Management}, 
  year={2021},
  volume={9},
  number={},
  pages={86166-86193},
  doi={10.1109/ACCESS.2021.3089032}}

@article{patel2025,
title = {Predicting remaining useful life of lithium-ion batteries: A review of degradation mechanisms and open-source data availability},
journal = {Future Batteries},
volume = {8},
pages = {100124},
year = {2025},
issn = {2950-2640},
doi = {https://doi.org/10.1016/j.fub.2025.100124},
url = {https://www.sciencedirect.com/science/article/pii/S2950264025001030},
author = {Kishan Patel and Vaidehi Gosala and Merten Stender and Moritz Braun and Sören Ehlers},
}

@article{wang2025,
title = {A comprehensive review of machine learning-based state of health estimation for lithium-ion batteries: data, features, algorithms, and future challenges},
journal = {Renewable and Sustainable Energy Reviews},
volume = {224},
pages = {116125},
year = {2025},
issn = {1364-0321},
doi = {https://doi.org/10.1016/j.rser.2025.116125},
url = {https://www.sciencedirect.com/science/article/pii/S1364032125007981},
author = {Yaxuan Wang and Shilong Guo and Yue Cui and Liang Deng and Lei Zhao and Junfu Li and Zhenbo Wang},
}

@misc{liu2024,
  author       = {Shiyun Liu and contributors},
  title        = {{Iontech}: Open-Source Battery Monitoring \& Modeling Resources},
  howpublished = {\url{https://github.com/shiyunliu-battery/Iontech}},
  year         = {2024},
  note         = {GitHub repository. Accessed: 2026-10-12}
}

@misc{gasper2023,
  author       = {Paul J. Gasper and contributors},
  title        = {{awesome-battery-data}: An awesome list of open-source battery data},
  howpublished = {\url{https://github.com/pauljgasper/awesome-battery-data}},
  year         = {2025},
  note         = {GitHub repository. Accessed: 2026-10-12}
}

@misc{lappemic2023,
  author       = {Lappemic and contributors},
  title        = {open-source-battery-data: A Collection of Open-Source Battery Datasets},
  howpublished = {\url{https://github.com/lappemic/open-source-battery-data}},
  year         = {2024},
  note         = {GitHub repository. Accessed: 2026-10-12}
}

@misc{batteryarchive,
  author       = {{Sandia National Laboratories}},
  title        = {Battery Archive},
  howpublished = {\url{https://batteryarchive.org}},
  note         = {Public repository of battery cycling data. Accessed: 2026-12-08}
}

@inproceedings{zhang2024,
  title={Battery{ML}: An Open-source Platform for Machine Learning on Battery Degradation},
  author={Han Zhang and Xiaofan Gui and Shun Zheng and Ziheng Lu and Yuqi Li and Jiang Bian},
  booktitle={The Twelfth International Conference on Learning Representations},
  year={2024}
}

@inproceedings{tan2025,
author = {Tan, Ruifeng and Hong, Weixiang and Tang, Jiayue and Lu, Xibin and Ma, Ruijun and Zheng, Xiang and Li, Jia and Huang, Jiaqiang and Zhang, Tong-Yi},
title = {BatteryLife: A Comprehensive Dataset and Benchmark for Battery Life Prediction},
year = {2025},
isbn = {9798400714542},
publisher = {Association for Computing Machinery},
address = {New York, NY, USA},
url = {https://doi.org/10.1145/3711896.3737372},
doi = {10.1145/3711896.3737372},
booktitle = {Proceedings of the 31st ACM SIGKDD Conference on Knowledge Discovery and Data Mining V.2},
pages = {5789–5800},
numpages = {12},
location = {Toronto ON, Canada},
series = {KDD '25}
}

@article{herring2020,
title = {BEEP: A Python library for Battery Evaluation and Early Prediction},
journal = {SoftwareX},
volume = {11},
pages = {100506},
year = {2020},
issn = {2352-7110},
doi = {https://doi.org/10.1016/j.softx.2020.100506},
url = {https://www.sciencedirect.com/science/article/pii/S2352711020300492},
author = {Patrick Herring and Chirranjeevi Balaji Gopal and Muratahan Aykol and Joseph H. Montoya and Abraham Anapolsky and Peter M. Attia and William Gent and Jens S. Hummelshøj and Linda Hung and Ha-Kyung Kwon and Patrick Moore and Daniel Schweigert and Kristen A. Severson and Santosh Suram and Zi Yang and Richard D. Braatz and Brian D. Storey},
}

@article{goodenough2013,
    author = {Goodenough, John B. and Park, Kyu-Sung},
    title = {The Li-Ion Rechargeable
Battery: A Perspective},
    journal = {Journal of the American Chemical Society},
    volume = {135},
    number = {4},
    pages = {1167-1176},
    year = {2013},
    month = {01},
    issn = {0002-7863},
    doi = {10.1021/ja3091438},
    url = {https://doi.org/10.1021/ja3091438},
    eprint = {https://pubs.acs.org/jacsat/article-pdf/135/4/1167/13510500/ja3091438.pdf},
}

@Article{ntombela2026,
AUTHOR = {Ntombela, Mlungisi},
TITLE = {A Comprehensive Review of Artificial Intelligence-Driven Battery Management and Emerging Battery Technologies for Electric Vehicles},
JOURNAL = {Energies},
VOLUME = {19},
YEAR = {2026},
NUMBER = {19},
ARTICLE-NUMBER = {4717},
URL = {https://www.mdpi.com/1996-1073/19/19/4717},
ISSN = {1996-1073},
DOI = {10.3390/en19194717}
}

@article{mviri2022,
author = {Mpio Mviri, Franck Soleil},
year = {2022},
month = {05},
pages = {012016},
title = {Battery storage systems in electric power grid: A review},
volume = {2276},
journal = {Journal of Physics: Conference Series},
doi = {10.1088/1742-6596/2276/1/012016}
}

@article{li2024,
title = {Batteries boost the internet of everything: technologies and potential orientations in renewable energy sources, new energy vehicles, energy interconnection and transmission},
journal = {Sustainable Energy, Grids and Networks},
volume = {37},
pages = {101273},
year = {2024},
issn = {2352-4677},
doi = {https://doi.org/10.1016/j.segan.2024.101273},
url = {https://www.sciencedirect.com/science/article/pii/S235246772400002X},
author = {Wei Li and Rongguo Cheng and Akhil Garg and Ningbo Wang and Liang Gao},
}

@article{ding2025,
title = {Accelerating rate calorimetry: History, state of the art and perspectives},
journal = {Chemical Thermodynamics and Thermal Analysis},
volume = {18},
pages = {100182},
year = {2025},
issn = {2667-3126},
doi = {https://doi.org/10.1016/j.ctta.2025.100182},
url = {https://www.sciencedirect.com/science/article/pii/S2667312625000227},
author = {Jiong Ding and Kaixuan Liu and Chenyu Xu and Jiaming Li and Xu Yan and Jinchao Liang and Meng Feng and Arcady A. Kossoy and Jinxin Xu and Dongfang Hu},
}

@article{lam2025,
title = {A decade of insights: Delving into calendar aging trends and implications},
journal = {Joule},
volume = {9},
number = {1},
pages = {101796},
year = {2025},
issn = {2542-4351},
doi = {https://doi.org/10.1016/j.joule.2024.11.013},
url = {https://www.sciencedirect.com/science/article/pii/S2542435124005105},
author = {Vivek N. Lam and Xiaofan Cui and Florian Stroebl and Maitri Uppaluri and Simona Onori and William C. Chueh},
}

@article{lazanas2023,
    author = {Lazanas, Alexandros
Ch. and Prodromidis, Mamas I.},
    title = {Electrochemical Impedance Spectroscopy---A Tutorial},
    journal = {ACS Measurement Science Au},
    volume = {3},
    number = {3},
    pages = {162-193},
    year = {2023},
    month = {06},
    issn = {2694-250X},
    doi = {10.1021/acsmeasuresciau.2c00070},
    url = {https://doi.org/10.1021/acsmeasuresciau.2c00070},
    eprint = {https://pubs.acs.org/amachv/article-pdf/3/3/162/2971703/tg2c00070.pdf},
}

@article{tomaszewska2019,
title = {Lithium-ion battery fast charging: A review},
journal = {eTransportation},
volume = {1},
pages = {100011},
year = {2019},
issn = {2590-1168},
doi = {https://doi.org/10.1016/j.etran.2019.100011},
url = {https://www.sciencedirect.com/science/article/pii/S2590116819300116},
author = {Anna Tomaszewska and Zhengyu Chu and Xuning Feng and Simon O'Kane and Xinhua Liu and Jingyi Chen and Chenzhen Ji and Elizabeth Endler and Ruihe Li and Lishuo Liu and Yalun Li and Siqi Zheng and Sebastian Vetterlein and Ming Gao and Jiuyu Du and Michael Parkes and Minggao Ouyang and Monica Marinescu and Gregory Offer and Billy Wu},
}

@article{li2025,
title = {Fault detection for lithium-ion batteries of electric vehicles with spatio-temporal autoencoder},
journal = {Applied Energy},
volume = {392},
pages = {125933},
year = {2025},
issn = {0306-2619},
doi = {https://doi.org/10.1016/j.apenergy.2025.125933},
url = {https://www.sciencedirect.com/science/article/pii/S0306261925006634},
author = {Heng Li and Zhijun Liu and Muaaz {Bin Kaleem} and Lijun Duan and Siqi Ruan and Weirong Liu},
}

@article{yu2026,
title = {Optimization of multi-stage constant currents fast charging protocol with negative pulses considering Lithium plating, stripping, and heat generation rates for Lithium-ion batteries},
journal = {Applied Energy},
volume = {404},
pages = {127130},
year = {2026},
issn = {0306-2619},
doi = {https://doi.org/10.1016/j.apenergy.2025.127130},
url = {https://www.sciencedirect.com/science/article/pii/S0306261925018604},
author = {Kyungjin Yu and Munnyeong Choi and Adekanmi Miracle Adeyinka and Xiaoniu Du and Song-Yul Choe and Wooju Lee},
}

@article{bottiger2017,
title = {Systematic experimental pulse test investigation for parameter identification of an equivalent based lithium-ion battery model},
journal = {Energy Procedia},
volume = {135},
pages = {337-346},
year = {2017},
note = {11th International Renewable Energy Storage Conference, IRES 2017, 14-16 March 2017, Düsseldorf, Germany},
issn = {1876-6102},
doi = {https://doi.org/10.1016/j.egypro.2017.09.525},
url = {https://www.sciencedirect.com/science/article/pii/S1876610217346301},
author = {Michael Böttiger and Martin Paulitschke and Thilo Bocklisch},
}

@article{li2024kpd,
title = {Data-driven degradation trajectory prediction and online knee point identification of battery in electric vehicles},
journal = {Engineering Failure Analysis},
volume = {159},
pages = {108154},
year = {2024},
issn = {1350-6307},
doi = {https://doi.org/10.1016/j.engfailanal.2024.108154},
url = {https://www.sciencedirect.com/science/article/pii/S1350630724002000},
author = {Kailing Li and Naiming Xie and Ou Tang},
}

@article{borger2019,
title = {Thermal runaway and thermal runaway propagation in batteries: What do we talk about?},
journal = {Journal of Energy Storage},
volume = {24},
pages = {100649},
year = {2019},
issn = {2352-152X},
doi = {https://doi.org/10.1016/j.est.2019.01.012},
url = {https://www.sciencedirect.com/science/article/pii/S2352152X18305061},
author = {Alexander Börger and Jan Mertens and Heinz Wenzl},
}

@article{kapoor2023,
title = {Leakage and the reproducibility crisis in machine-learning-based science},
journal = {Patterns},
volume = {4},
number = {9},
pages = {100804},
year = {2023},
issn = {2666-3899},
doi = {https://doi.org/10.1016/j.patter.2023.100804},
url = {https://www.sciencedirect.com/science/article/pii/S2666389923001599},
author = {Sayash Kapoor and Arvind Narayanan},
}

@article{geslin2023,
  author  = {Geslin, Alexis and van Vlijmen, Bruis and Cui, Xiao and Bhargava, Arjun and Asinger, Patrick A. and Braatz, Richard D. and Chueh, William C.},
  title   = {Selecting the appropriate features in battery lifetime predictions},
  journal = {Joule},
  volume  = {7},
  number  = {9},
  pages   = {1956--1965},
  year    = {2023},
  doi     = {10.1016/j.joule.2023.07.021}
}

@article{severson2019,
  author  = {Severson, Kristen A. and Attia, Peter M. and Jin, Norman and Perkins, Nicholas and Jiang, Benben and
             Yang, Zi and Chen, Michael H. and Aykol, Muratahan and Herring, Patrick K. and Fraggedakis, Dimitrios and
             Bazant, Martin Z. and Harris, Stephen J. and Chueh, William C. and Braatz, Richard D.},
  title   = {Data-driven prediction of battery cycle life before capacity degradation},
  journal = {Nature Energy},
  volume  = {4},
  number  = {5},
  pages   = {383--391},
  year    = {2019},
  doi     = {10.1038/s41560-019-0356-8}
}

@misc{zhu2026,
      title={BatteryLake: Agentic, Physics-Grounded Curation of Heterogeneous Battery Aging Data and Benchmarking}, 
      author={Tianwen Zhu and Hao Wang and Yonggang Wen},
      year={2026},
      eprint={2607.09762},
      archivePrefix={arXiv},
      primaryClass={cs.AI},
      url={https://arxiv.org/abs/2607.09762}, 
}

@article{bdc,
  author    = {Hassini, Marwan and Dechent, Philipp and Luciani, Sara and Liu, Shiyun and Clark, Simon and Gasper, Paul and dos Reis, Gonçalo},
  title     = {The Battery Data Commons registry},
  journal   = {Joule},
  year      = {2026},
  volume    = {10},
  number    = {11},
  pages     = {102712},
  publisher = {Elsevier},
  doi       = {10.1016/j.joule.2026.102712},
  url       = {https://doi.org/10.1016/j.joule.2026.102712},
  issn      = {2542-4785}
}

@misc{BatteryDataFormat,
  author       = {{Battery Data Alliance}},
  title        = {Battery Data Format (BDF)},
  year         = {2024},
  howpublished = {\url{https://battery-data-alliance.github.io/battery-data-format/}},
  url          = {https://battery-data-alliance.github.io/battery-data-format/}
}

@article{Zech2018,
  author  = {Zech, John R. and Badgeley, Marcus A. and Liu, Manway and Costa, Anthony B. and Titano, Joseph J. and Oermann, Eric Karl},
  title   = {Variable generalization performance of a deep learning model to detect pneumonia in chest radiographs: a cross-sectional study},
  journal = {PLoS Medicine},
  year    = {2018},
  volume  = {15},
  number  = {11},
  pages   = {e1002683},
  doi     = {10.1371/journal.pmed.1002683}
}

@article{Roberts2017,
  author  = {Roberts, David R. and Bahn, Volker and Ciuti, Simone and Boyce, Mark S. and Elith, Jane and Guillera-Arroita, Gurutzeta and Hauenstein, Severin and Lahoz-Monfort, Jos{\'e} J. and Schr{\"o}der, Boris and Thuiller, Wilfried and Warton, David I. and Wintle, Brendan A. and Hartig, Florian and Dormann, Carsten F.},
  title   = {Cross-validation strategies for data with temporal, spatial, hierarchical, or phylogenetic structure},
  journal = {Ecography},
  year    = {2017},
  volume  = {40},
  number  = {8},
  pages   = {913--929},
  doi     = {10.1111/ecog.02881}
}

@article{Meredig2018,
  author  = {Meredig, Bryce and Antono, Erin and Church, Carena and Hutchinson, Maxwell and Ling, Julia and Paradiso, Sean and Blaiszik, Ben and Foster, Ian and Gibbons, Brenna and Hattrick-Simpers, Jason and Mehta, Apurva and Ward, Logan},
  title   = {Can machine learning identify the next high-temperature superconductor? {E}xamining extrapolation performance for materials discovery},
  journal = {Molecular Systems Design \& Engineering},
  year    = {2018},
  volume  = {3},
  number  = {5},
  pages   = {819--825},
  doi     = {10.1039/C8ME00012C}
}

@misc{redoxhub2026,
  author       = {Nicoletti, Emanuele and Pittorino, Fabrizio and Poh, Wesley Qi Tong and Achatz, Simon and Roveri, Manuel},
  title        = {{RedoX Battery Hub}},
  year         = {2026},
  howpublished = {Zenodo, version 1.0.0},
  doi          = {10.5281/zenodo.25201474}
}

\end{document}